\documentclass[11pt,a4paper]{article}

\usepackage[
  left=2.4cm,
  right=2.4cm,
  top=2.5cm,
  bottom=2.5cm,
  headheight=15pt
]{geometry}

\usepackage[T1]{fontenc}
\usepackage[utf8]{inputenc}
\usepackage{lmodern}
\usepackage{microtype}

\usepackage{amsmath,amssymb,amsfonts,mathtools}
\usepackage{amsthm}
\usepackage{bm}
\usepackage{cancel}
\usepackage{empheq}
\usepackage{nicefrac}

\usepackage{graphicx}
\usepackage[table]{xcolor}
\definecolor{lightgreen}{RGB}{225,245,225}
\usepackage{booktabs}
\usepackage{tabularx}
\usepackage{array}
\usepackage{multirow}
\usepackage{makecell}
\usepackage{adjustbox}
\usepackage{subcaption}
\usepackage{wrapfig}
\usepackage{float}
\usepackage{siunitx}

\usepackage{algorithm}
\usepackage{algpseudocode}
\usepackage{listings}
\usepackage[most,breakable]{tcolorbox}

\usepackage{enumitem}
\usepackage{textcomp}
\usepackage[normalem]{ulem}
\usepackage{xurl}
\setlist{noitemsep,topsep=2pt}

\usepackage[numbers,sort&compress]{natbib}
\usepackage[
  colorlinks=true,
  linkcolor=blue,
  citecolor=blue,
  urlcolor=blue,
  breaklinks=true
]{hyperref}
\usepackage[nameinlink,noabbrev]{cleveref}

\usepackage{fancyhdr}
\usepackage{lastpage}
\allowdisplaybreaks[4]
\title{Agentic Continual Pre-training for Data Science Agents}
\author{
  {Bingnan Xiao\textsuperscript{1,2}\thanks{{Work done during internship at Ant Group.}}, Shupeng Kang\textsuperscript{2}, Mingjun Ma\textsuperscript{2}, Keke Han\textsuperscript{2},}\\
  {Jun Xu\textsuperscript{2}, Huan Rao\textsuperscript{2}, Dong Peng\textsuperscript{2}, and Liang Chen\textsuperscript{2}}\\[0.4em]
  {\small{\textsuperscript{1}Fudan University\qquad\textsuperscript{2}Ant AI Security Lab}}
}
\date{}

\begin{document}
\maketitle

\begin{abstract}
Large language models (LLMs) are increasingly used as data-science agents that perform tasks by analyzing complex datasets. Data-science agents connect analysis procedures to the meaning and structure of the data and revise their analyses in response to execution feedback, and are typically developed through supervised fine-tuning (SFT) and reinforcement learning (RL). In this paper, we introduce Agentic Continual Pre-training (Agentic CPT) to train models on data analysis tasks before post-training. We first generate capability cards from analysis code and its input data, and run selected questions from the cards on the same data to collect tool-interaction trajectories. We apply Agentic CPT to Qwen3.5-4B and Qwen3.5-9B. Evaluation on DABStep and CoDA-Bench shows effective improvements over the corresponding models trained without CPT, indicating that data-science agents significantly benefit from learning analysis knowledge and tool interaction through Agentic CPT.
\end{abstract}

\section{Introduction}
LLM-based data-science agents answer natural-language requests by analyzing external datasets. For a quantitative task, the agent must determine which data to use and how to compute the requested quantity. For example, a table join can execute successfully and return multiple rows for the same entity, leading to overcounting. The agent must check intermediate results and revise the calculation when it detects such errors. Data interpretation and the use of execution feedback are therefore central to these tasks \cite{jing2024dsbench,zhang2026codabench}.

Instruction tuning improves generalization to unseen tasks~\cite{flanv2}. InstructGPT follows supervised fine-tuning (SFT) on human demonstrations with reinforcement learning (RL) guided by human preferences~\cite{RLHF2022}. For data analysis, DataMind trains on expert trajectories and dynamically adjusts the relative weights of its SFT and RL losses~\cite{qiao2025datamind}. Paired with their input data, existing notebooks and scripts provide another source of worked examples for training data-science agents.

Continual pre-training (CPT) allows a base model learn from analyses documented in notebooks and scripts before SFT or RL, using the same next-token objective as in its original pre-training~\cite{gururangan2020don,ke2023continual}.
Recent studies have applied agentic mid-training to deep research, software engineering, and general tool use \cite{agentfounder2025,zeng2026davinci,jiang2026midtoolmidtrainingdatasynthesis}. 
{
Our team has developed \textbf{Lemon}, a family of models targeting distinct yet complementary capabilities through extensive explorations in mid-training and post-training. The Lemon family includes \textbf{Lemon-Agentic} and \textbf{LemonDecider}. Specifically, Lemon-Agentic is a series of models designed to enhance agentic capabilities in the field of data science across diverse business domains, while LemonDecider~\cite{inclusionai2026lemondecider}, which we have open-sourced, is a Jev-like~\cite{almeida2026jev}  System One model designed for fast, structured decision-making, mapping its input directly to a machine-readable choice or score in a single forward pass.
}
Building on recent studies and our experience on Lemon, we further explore Agentic Continual Pre-training (Agentic CPT) for data-science agents.
Before SFT and RL, we train the base model on analysis examples that link questions to the relevant data and computations, and on tool-interaction trajectories that show how agents use execution feedback to check or revise their analyses.

\begin{figure}[t]
  \centering
  \includegraphics[width=\linewidth]{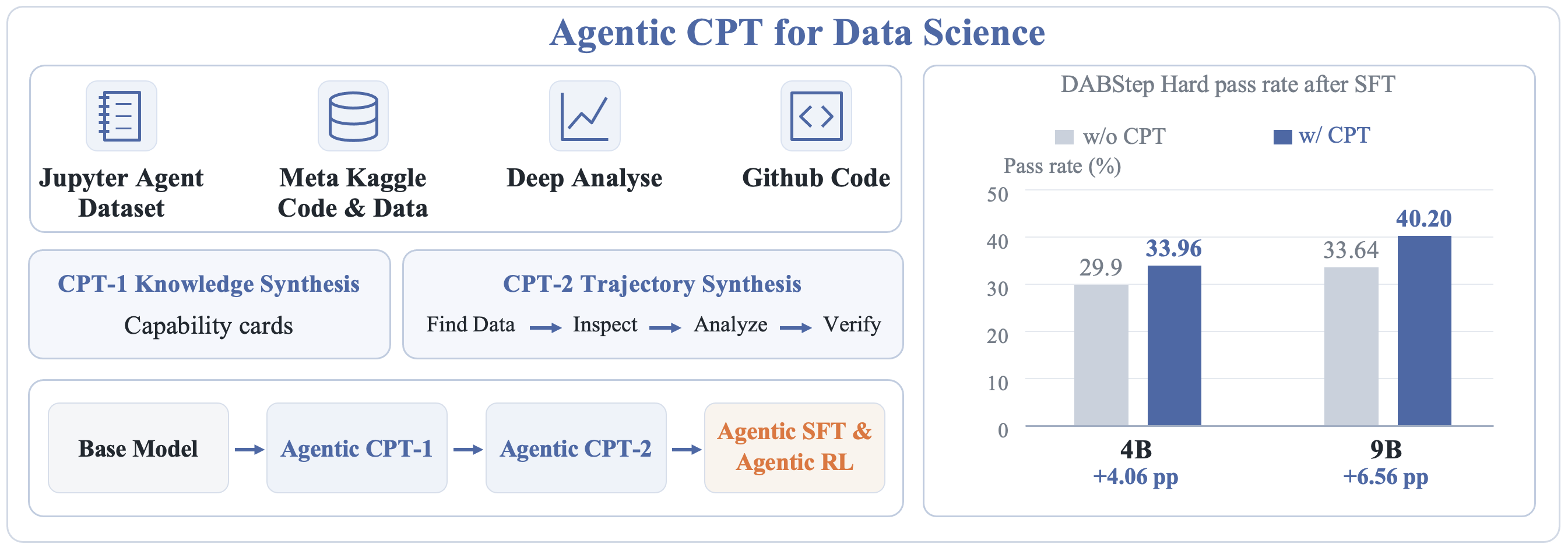}
  \caption{ Overview of the proposed Agentic CPT pipeline, from diverse data sources and trajectory collection through the Backbone--CPT-1--CPT-2--SFT--Agentic RL stages. The right panel reports the DABStep pass-rate comparison across different models. }
  \label{fig:agentic-cpt-system}
\end{figure}

In this paper, we propose two sequential CPT training stages, CPT1 and CPT2, as shown in Fig.~\ref{fig:agentic-cpt-system}. For CPT1, we pair analysis code with its input data to build task environments and generate \textbf{capability cards} that describe the relevant data, the computation, and how to verify the result. For CPT2, we run selected queries from these cards in their corresponding data environments to generate tool-interaction trajectories. We compare Qwen3.5-4B and Qwen3.5-9B with and without Agentic CPT on DABStep and CoDA-Bench \cite{egg2025dabstep,zhang2026codabench}. Across the benchmarks, both models perform better after SFT with Agentic CPT than without it. Meanwhile, we observe that the performance gains persist after RL at both model sizes.

Our contributions are threefold:
\begin{itemize}
    \item We construct capability cards from analysis code and its input data, adapting questions to what can be answered in each task environment.

    \item We develop a two-stage Agentic CPT recipe in which selected analysis tasks are presented first as capability cards and then as trajectories generated by running the same queries in the corresponding data environments.

    \item We show that Agentic CPT improves downstream data-science performance after SFT and RL at both model sizes, with gains in both file discovery and final-answer accuracy.
\end{itemize}

\section{Agentic CPT for Data Science}

In this section, we place two Agentic CPT stages before SFT and RL, as illustrated in Fig. 1. Each analysis task is specified by a question and the data files in its environment. In CPT1, the model learns reusable analysis procedures from constructed capability cards and verifies them using analysis code and its associated data. For CPT2, we run selected questions from the cards and filter the resulting tool-interaction trajectories for training.

\subsection{Agentic CPT1}
\subsubsection{Data Construction and Processing}
\begin{figure}[H]
  \centering
  \includegraphics[width=\linewidth]{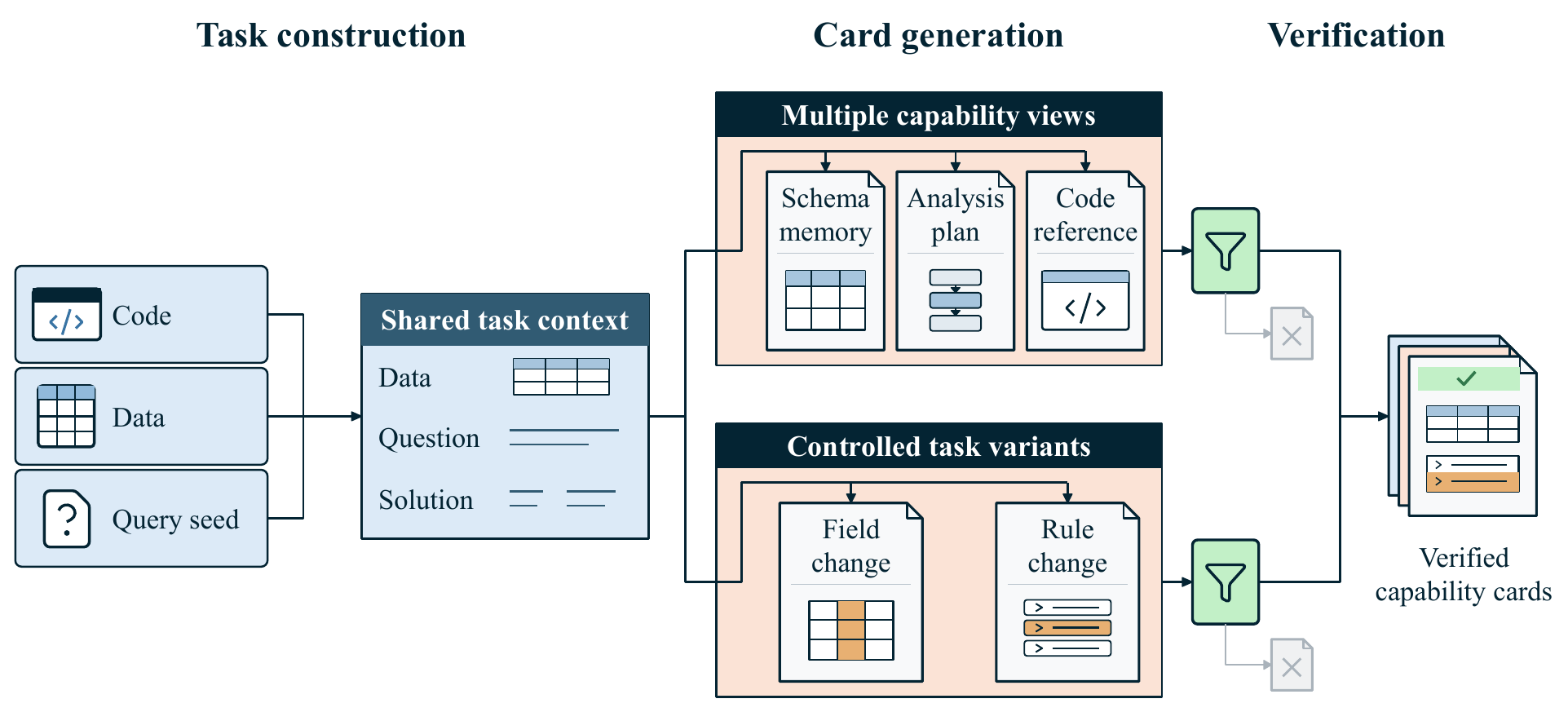}
  \caption{CPT1 data construction from code and associated data.}
  \label{fig:cpt1-data-synthesis}
\end{figure}

Fig.~\ref{fig:cpt1-data-synthesis} summarizes the construction flow of CPT1's capability cards from the task environments. Here, each task environment contains an analysis program, its input data, and a list of required files. The program documents the original computation and its data dependencies, and we use it to infer a task question when needed. We use LLM model generation and expert refinement to create query seeds, each specifying an analysis intent or a question template. We match seeds to environments using predefined tags and adapt the questions to the available files, field meanings, and relationships between tables. Meanwhile, when adaptation changes the task, scripts are further utilized to obtain a corresponding reference procedure and computational results. Each resulting task is represented as a \textbf{\{Data, Question, Solution\}} instance.

We use an LLM to generate capability cards from \{Data, Question, Solution\} instances using the sources shown in Fig.~\ref{fig:agentic-cpt-system}, including the Jupyter Agent Dataset~\cite{colle2025jupyteragentdataset}, Meta Kaggle Data~\cite{kagglemetakaggle,kagglemetakagglecode}, DeepAnalyze~\cite{zhang2025deepanalyze}, and GitHub code~\cite{githubplatform}. Given an adapted question, its associated data, and the reference procedure, multiple cards are generated from the same task seed to cover different capability perspectives listed in Table~\ref{tab:cpt1-card-types}. The cards connect computational steps to the field meanings, units, record granularity, and table relationships on which those steps depend. Controlled task variants are also constructed by changing fields, data subsets, or rules while preserving the underlying analysis procedure.

Descriptions of fields, units, and table relationships are checked against the input data and source materials, while numerical results are verified through execution or recomputation. For controlled task variants, computations under both the original and modified conditions are checked using independent implementations. For code-reference cards based on source SQL, we compare SQLite and DuckDB outputs as row multisets to check consistency across engines. For SQL repair candidates, we document any adaptations to tie handling or case sensitivity and recompute the results under the stated rules. Only candidates that pass the relevant checks are retained, while unresolved cases remain excluded. Retained SQL repair cards preserve the failed comparison, the documented rule adaptation, and the recomputed result.

\subsubsection{Analysis}

We organize CPT1 cards around eight capability labels, as listed in Table~\ref{tab:cpt1-card-types}, to reflect the judgments a data-science agent makes throughout an analysis. An agent must interpret what each record represents, choose computations appropriate to that level of detail, and use intermediate results to decide whether to proceed or revise an earlier step. These labels guide the synthesis of cards from each task. Organizing cards by capability gives the model practice making the same decision under different conditions. Verifying a customer count requires counting rows when each row represents one customer and counting distinct customer IDs when each row represents a transaction. The same approach could be applied beyond data science by defining a capability taxonomy for the target domain and generating cards that target each capability.

\begin{table}[H]
  \centering
  \small
  \caption{CPT1 capability labels. A card may carry more than one label.}
  \label{tab:cpt1-card-types}
  \setlength{\tabcolsep}{4.5pt}
  \renewcommand{\arraystretch}{1.12}
  \begin{tabularx}{\linewidth}{@{}>{\raggedright\arraybackslash}p{0.17\linewidth}>{\raggedright\arraybackslash}p{0.265\linewidth}>{\raggedright\arraybackslash}X@{}}
    \toprule
    \textbf{Role} & \textbf{Capability label} & \textbf{What the agent must do} \\
    \midrule
    Interpret inputs & Schema Memory & Interpret fields, units, and relationships between tables. \\
    \midrule
    Plan and execute & Analysis Plan & Identify the analysis steps and the inputs each requires. \\
    & Code Reference & Implement a computation for the given inputs. \\
    & Grounded Local Decision & Choose the next action using the evidence available at that step. \\
    \midrule
    Check and revise & Verification Memory & Check an output against the data or a reference result. \\
    & Counterfactual Diagnosis & Trace how a change in inputs or rules affects the result. \\
    & Repair Memory & Diagnose a failed attempt and verify the correction. \\
    \midrule
    Complete solution & Solver Document & Work through the analysis from the question to a supported conclusion. \\
    \bottomrule
  \end{tabularx}
\end{table}

\noindent
\begin{minipage}[t]{0.425\linewidth}
  \vspace{0pt}
  In the t-SNE projection illustrated in Fig.~\ref{fig:cpt1-card-tsne}, cards with the same capability label often cluster locally, yet some labels, including Verification Memory, appear in several distinct groups. This spread reflects differences in how the same capability is used across tasks. For example, two Verification Memory cards both ask the agent to check a result, but one checks whether measurements remain correctly paired after filtering and the other whether a join has counted a record twice. These examples show how verification takes different forms across tasks. A single card can also exercise more than one capability.
\end{minipage}\hfill
\begin{minipage}[t]{0.55\linewidth}
  \vspace{0pt}
  \centering
  \captionsetup{type=figure}
  \includegraphics[width=\linewidth]{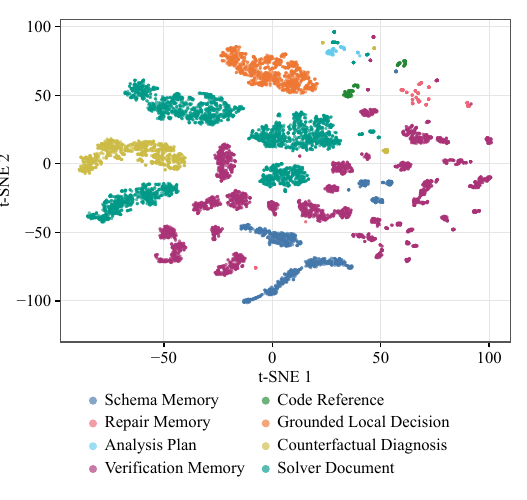}
  \caption{t-SNE visualization}
  \label{fig:cpt1-card-tsne}
\end{minipage}

\subsection{Agentic CPT2}
\subsubsection{Query Construction}

For CPT2, we run selected CPT1 queries against their original data files. Keeping the inputs fixed lets us record how the agent carries out the analysis described in the card.

We supplement the card-derived queries with questions from the Jupyter Agent Dataset~\cite{colle2025jupyteragentdataset}. These notebook-derived questions come with reference answers and information about the files used in the original analysis, making them suitable for execution once the inputs are recovered. For tasks derived from Kaggle notebooks, we use the \texttt{KernelVersionId} to trace each notebook version in Meta Kaggle Code to its original input files. For tasks with a reference answer, we generate a script that compares the agent’s computed result with that answer.

\subsubsection{Trajectory Synthesizing and Processing}

We use OpenHands~\cite{wang2025openhands} to collect multiple execution paths for a given query with its input files held fixed. Across attempts, the agent may inspect different tables or compute the requested quantity in different ways. We record each tool call together with its output and the action that follows. This preserves the point at which the paths diverge: one computation may produce a result ready for verification, while another yields an observation that prompts the agent to revisit an earlier step.

Repair trajectories include errors encountered during execution and errors introduced during trajectory construction. When a result fails a reference check, the agent receives the reported discrepancy together with the preceding execution context and can revise the calculation.
In the run in Appendix~\ref{app:cpt2-trajectory-example}, the agent's search for the two temperature columns returned no matches. From the headers printed by the failed call, the agent identified the leading spaces, stripped them, and selected both columns by name to compute their standard deviations.

We retain direct completions and repair segments for which the execution record shows what failed, what the agent changed, and how the correction was verified. The evidence required depends on the failure: the expected intermediate table can confirm that a previously blocked operation now runs, while a correction to a numerical result requires a check on the revised value. Once the affected step has been verified, the segment can be retained even if the run ends before the agent answers the full query. We split long trajectories at decision boundaries, keeping the observations needed to understand the next action, and exclude unrecoverable loops. We remove exact duplicates using SHA-256 hashes of normalized text and near-duplicates using MinHash LSH~\cite{jiang2026midtoolmidtrainingdatasynthesis}. We control the share of repair examples by sample count to maintain coverage of direct completions.

\subsubsection{Analysis}

A successful calculation can still leave open whether the result answers the question. CPT2 includes direct calculations alongside trajectories in which the agent checks an earlier decision before reporting a result. In one fee analysis, for example, checking which rules belonged in the average confirmed the mean the agent had already computed. In repair trajectories, a failed check helps the agent locate the step to revise. Together, these paths give the model examples of how to judge when a result is ready to report and where to resume the analysis when it needs correction.

Conventional CPT on domain text and code exposes the model to established ways of solving analysis problems. A finished script, however, can contain the correct implementation while leaving little indication of when an earlier approach needs to change. Agentic CPT extends the same next-token prediction objective to decisions made during execution.
In Fig.~\ref{fig:openhands-merchant-fraud-repair}, the error message gives no column names. The headers printed just before the error show why the search failed and explain the agent's next edit. Even an unfinished run can therefore supply an example of how to recover from a particular error. Appendix~\ref{sec:feedback-recovery} further compares how models continue from the same error states.

\section{Experiment}
\subsection{Setup}
\textbf{Models and training.} We study whether Agentic CPT before post-training improves performance on data-science tasks. For Qwen3.5-4B-Base and Qwen3.5-9B-Base, we start SFT either from the original base model or from the checkpoint trained first on capability cards (CPT1) and then on tool-interaction trajectories (CPT2). At each scale, we compare the resulting models after SFT and again after RL to test whether any advantage persists. Table~\ref{tab:app-training-details} lists the specific training configurations.

\textbf{Benchmarks and metrics.} We evaluate on the Hard subsets of DABStep~\cite{egg2025dabstep} and CoDA-Bench~\cite{zhang2026codabench}. DABStep tests whether an agent can apply rules from payment documentation to multi-step calculations over transaction data. We report the fraction of tasks answered correctly. CoDA-Bench requires the agent to locate the data it needs among many candidate files. A final answer alone does not reveal whether the agent found those files, so we report both Discovery Accuracy (DA) for finding the required files and Execution Accuracy (EA) for producing the correct answer, each measured over all evaluated tasks. We also assess general-capability retention on MATH-500~\cite{hendrycks2021math,lightman2024math500}, HumanEval~\cite{chen2021humaneval}, and GPQA-Diamond~\cite{rein2024gpqa}.

\textbf{Evaluation protocol.} For each data-science benchmark, we evaluate our checkpoints on the same tasks using the same verifier in an OpenHands-based harness. For DABStep, we use a local implementation of the benchmark scorer. We report score differences in percentage points (pp).

\subsection{Main Results}
\label{sec:main-results}
\begin{table}[H]
  \centering
  \small
  \setlength{\tabcolsep}{3.5pt}
  \renewcommand{\arraystretch}{1.12}
  \caption{Data-agent performance on DABStep and CoDA-Bench.}
  \label{tab:main-data-agent-results}
  \begin{tabularx}{\linewidth}{@{}>{\raggedright\arraybackslash}Xrrr@{}}
    \toprule
     & \multicolumn{1}{c}{\textbf{DABStep Hard}} & \multicolumn{2}{c}{\textbf{CoDA-Bench Hard}} \\
    \cmidrule(lr){2-2}\cmidrule(l){3-4}
    \textbf{Training configuration} & \textbf{Pass rate} & \textbf{DA} & \textbf{EA} \\
    \midrule
    \multicolumn{4}{@{}l}{\textit{Model reference}} \\
    Qwen3.5-397B-A17B & 36.0\% & 25.2\% & 26.89\% \\
    \midrule
    \multicolumn{4}{@{}l}{\textit{Qwen3.5-4B}} \\
    Base & 19.0\% & 6.72\% & 7.56\% \\
    \addlinespace[2pt]
    Base + SFT & 29.9\% & 11.76\% & 13.45\% \\
    Base + CPT1 + CPT2 + SFT & \textbf{33.96\%} & \textbf{15.97\%} & \textbf{17.65\%} \\
    \addlinespace[2pt]
    Base + SFT + RL & 31.78\% & 13.45\% & 15.13\% \\
    Base + CPT1 + CPT2 + SFT + RL & \textbf{35.83\%} & \textbf{17.65\%} & \textbf{18.49\%} \\
    \midrule
    \multicolumn{4}{@{}l}{\textit{Qwen3.5-9B}} \\
    Base & 24.03\% & 9.24\% & 10.92\% \\
    \addlinespace[2pt]
    Base + SFT & 33.64\% & 15.13\% & 17.65\% \\
    Base + CPT1 + CPT2 + SFT & \textbf{40.20\%} & \textbf{21.01\%} & \textbf{22.69\%} \\
    \addlinespace[2pt]
    Base + SFT + RL & 38.33\% & 17.65\% & 19.33\% \\
    Base + CPT1 + CPT2 + SFT + RL & \textbf{41.43\%} & \textbf{21.85\%} & \textbf{23.53\%} \\
    \bottomrule
  \end{tabularx}
\end{table}

In Table~\ref{tab:main-data-agent-results}, the models trained with Agentic CPT outperform their no-CPT counterparts at both scales after SFT and retain an advantage after RL. On DABStep Hard, the 4B model leads by about four percentage points at both stages. At 9B, the gap narrows from 6.56 percentage points after SFT to 3.10 after RL. On CoDA-Bench, both model sizes show the same pattern across stages: with Agentic CPT, they find the required files more often and answer more tasks correctly. On DABStep Hard, the final 4B Agentic CPT model scores just below the Qwen3.5-397B-A17B reference, and the 9B model exceeds it by 5.43 percentage points.

In Table~\ref{tab:general-capability-4b}, the final Qwen3.5-4B checkpoint remains close to the base model on all three general benchmarks. Relative to the base model, the final checkpoint nearly matches the base model on MATH-500 (80.2\% versus 80.8\%), with only small declines on HumanEval and GPQA-Diamond. These results show that the agent largely retains the base model’s general capabilities while improving on data-science tasks with Agentic CPT.

\begin{table}[H]
  \centering
  \small
  \setlength{\tabcolsep}{5pt}
  \renewcommand{\arraystretch}{1.12}
  \caption{General benchmark performance of Qwen3.5-4B across training stages.}
  \label{tab:general-capability-4b}
  \begin{tabularx}{\linewidth}{@{}>{\raggedright\arraybackslash}Xrrr@{}}
    \toprule
    \textbf{Training configuration} & \textbf{MATH-500} & \textbf{HumanEval} & \textbf{GPQA-Diamond} \\
    \midrule
    \multicolumn{4}{@{}l}{\textit{Model reference}} \\
    Qwen3.5-397B-A17B & 84.6\% & 85.4\% & 88.4\% \\
    \midrule
    \multicolumn{4}{@{}l}{\textit{Qwen3.5-4B}} \\
    \textbf{Base} & 80.8\% & 47.6\% & 75.8\% \\
    Base + SFT & 79.4\% & 45.7\% & 73.2\% \\
    Base + SFT + RL & 78.4\% & 44.5\% & 71.7\% \\
    \textbf{Base + CPT1 + CPT2 + SFT + RL} & 80.2\% & 43.9\% & 72.2\% \\
    \bottomrule
  \end{tabularx}
\end{table}

\phantomsection
\label{sec:cpt-stage-ablation}
\label{sec:replay}
In Table~\ref{tab:cpt-stage-ablation}, we compare replay methods on DABStep Hard after training Qwen3.5-4B on either capability cards (CPT1 only) or tool-interaction trajectories (CPT2 only). Without replay, neither checkpoint solves any of the tasks. SFT replay restores the CPT1 checkpoint to roughly the base model's pass rate (18.90\% versus 19.0\%), while the CPT2 checkpoint already exceeds the base model. Keeping the replay queries fixed, we find that on-policy distillation (OPD) outperforms SFT replay with both types of CPT data. The difference is clearest for capability cards, where switching to OPD raises the pass rate to 23.40\%. SFT replay trains the agent to follow a fixed teacher demonstration. With OPD, the teacher scores each next token in the context of the agent's own preceding steps, so the agent continues to receive feedback even when it departs from the demonstrated path~\cite{agarwal2024onpolicy,lu2025onpolicydistillation}.

\begin{table}[H]
\centering\small
\renewcommand{\arraystretch}{1.1}
\caption{DABStep Hard pass rate for Qwen3.5-4B immediately after one CPT stage.}
\label{tab:cpt-stage-ablation}
\label{tab:app-pilot-ablation}
\label{tab:replay-comparison}
  \begin{tabularx}{0.77\linewidth}{@{}>{\raggedright\arraybackslash}Xrr@{}}
    \toprule
    \textbf{Replay method} & \textbf{CPT1 only} & \textbf{CPT2 only} \\
    \midrule
    No replay & 0\% & 0\% \\
    SFT replay & 18.90\% & 25.23\% \\
    OPD replay & \textbf{23.40\%} & \textbf{26.80\%} \\
    \bottomrule
  \end{tabularx}
\end{table}

In Table~\ref{tab:pilot-general-80}, we test whether the advantage of OPD on DABStep Hard extends to general-capability retention. We assembled an 80-question evaluation set covering mathematics, programming, knowledge, and reasoning. For both CPT1 and CPT2, the model trained with OPD scores closer to the base model than its SFT-replay counterpart on this 80-question set.

\begin{table}[H]
  \centering
  \small
  \setlength{\tabcolsep}{6pt}
  \renewcommand{\arraystretch}{1.1}
  \caption{Qwen3.5-4B general-capability check on a designed benchmark with 80 selected questions, which are collected from MATH-500~\cite{lightman2024math500}, MBPP~\cite{austin2021mbpp}, MMLU~\cite{hendrycks2021mmlu}, and BBH~\cite{suzgun2023bbh}.}
  \label{tab:pilot-general-80}
  \begin{tabularx}{0.77\linewidth}{@{}>{\raggedright\arraybackslash}Xr@{}}
    \toprule
    \textbf{4B Model Setting} & \textbf{Accuracy} \\
    \midrule
    \multicolumn{2}{@{}l}{\textit{Reference checkpoints}} \\
    Base & 91.25\% \\
    Base + SFT & 92.5\% \\
    Base + CPT1 + CPT2 + SFT & 87.5\% \\
    \midrule
    \multicolumn{2}{@{}l}{\textit{CPT1 only}} \\
    SFT replay & 83.75\% \\
    OPD replay & \textbf{87.5\%} \\
    \midrule
    \multicolumn{2}{@{}l}{\textit{CPT2 only}} \\
    SFT replay & 85.0\% \\
    OPD replay & \textbf{90.0\%} \\
    \bottomrule
  \end{tabularx}
\end{table}

\section{Related Work}

\subsection{Mid-training for Agentic Capability}

Continual pre-training adapts LLMs to additional domains and tasks \cite{gururangan2020don,ke2023continual}. Data mixtures and learning-rate schedules affect this adaptation, while mid-training studies examine the transition from general pre-training to downstream post-training \cite{gupta2023continual,parmar2024reuse,liu2025midtraining}.

Agentic mid-training extends this approach to reasoning and tool interaction. For deep research, AgentFounder constructs questions, plans, and reasoning from entity-indexed knowledge and expands action choices within trajectories \cite{agentfounder2025}; Tongyi DeepResearch combines agentic mid-training with automatic task synthesis and post-training \cite{team2025tongyi}. Software-engineering approaches retain repository context and execution history in training data, as in daVinci-Dev, or combine continued pre-training with downstream RL, as in Composer~2 \cite{zeng2026davinci,research2026composer2technicalreport}. MidTool combines filtered documents and code with context-grounded augmentation and trajectories derived from APIs, MCP skills, and collected rollouts \cite{jiang2026midtoolmidtrainingdatasynthesis}. SPT preserves supporting files within skill packages, State2State derives training tasks from explored environment states, and the operations-research component of SLAI T-Rex uses solver-verified optimization documents \cite{sun2026sptskillspretrainingdata, lei2026state2stateenvironmentderivedmidtrainingllm, li2026slaitrexfullparameterposttraining}. TrajLong converts interaction histories into long-context tasks for evidence grounding, aggregation, and state tracking \cite{peng2026trajlong}.

\subsection{Data-Science Agents and Tool-Use Data}

Data-science agents combine analysis planning with code execution and revision. DS-Agent retrieves Kaggle solutions through case-based reasoning, while Data Interpreter decomposes tasks into subproblems and revises code and dependencies during execution \cite{guo2024dsagent,hong2024datainterpreter}. DataMIND constructs queries and expert trajectories over data files and combines SFT with RL; DeepAnalyze uses data-grounded trajectory synthesis and curriculum-based agentic training \cite{qiao2025datamind,zhang2025deepanalyze}. Analytical experience can also be reused at inference time: DataCOPE extracts skills from exploration with unsupervised verifier signals, and recent work on visual data analysis distils experience about analytical operations and when to use charts \cite{qiu2026datacope,wang2026chartsepistemic}.

Tool-use research supplies interaction formats and methods for constructing training data. ReAct interleaves reasoning, actions, and observations, and Toolformer learns API calls through self-supervised annotation \cite{yao2023react,toolformer}. ToolLLM and ToolACE scale function-calling supervision \cite{qin2023toolllm,liu2024toolace}. APIGen verifies generated calls through format checks, execution, and semantic checks \cite{liu2024apigen}. APIGen-MT extends data generation to simulated human--agent interactions, while TOUCAN collects multi-turn trajectories through real MCP tool execution \cite{prabhakar2025apigenmt,xu2026toucan}.

Data-science benchmarks range from individual coding problems~\cite{lai2022ds1000} and prescribed analyses~\cite{hu2024infiagent,jing2024dsbench,shu2026darebench,zhang2026dibenchsystematicallygeneratingindomain} to complete workflows in a data environment~\cite{li2026dataspacebenchmarkingdataagents,rahman2026dsagentbenchagentsautomateendtoend}. DABStep and CoDA-Bench examine how agents answer questions using evidence from external files~\cite{egg2025dabstep,zhang2026codabench}. Recent failure analyses also examine data leakage and inappropriate validation that predictive performance alone can conceal \cite{li2026silentfailures}.

Table~\ref{tab:agentic-cpt-related-work} compares how closely related approaches use task environments and interaction trajectories during training.

\begin{table}[t]
\centering
\footnotesize
\setlength{\tabcolsep}{3.0pt}
\renewcommand{\arraystretch}{1.12}
\begin{tabularx}{\textwidth}{
  >{\hsize=1.30\hsize\raggedright\arraybackslash}X
  >{\hsize=1.00\hsize\centering\arraybackslash}X
  >{\hsize=.50\hsize\centering\arraybackslash}X
  >{\hsize=1.95\hsize\raggedright\arraybackslash}X
  >{\hsize=.50\hsize\centering\arraybackslash}X
  >{\hsize=1.00\hsize\centering\arraybackslash}X
  >{\hsize=.75\hsize\centering\arraybackslash}X}
\toprule
Work & Domain & CPT Stages & Data Sources & Data-Agentic & Environment\linebreak[4] Trajectories & CPT\linebreak[4] Ablation \\
\midrule
AgentFounder~\cite{agentfounder2025} & Deep Research & 2 & Web + synthesized & $\circ$ & $\odot$ & $\bullet$ \\
Tongyi DeepResearch~\cite{team2025tongyi} & Deep Research & 2 & Prior / simulated / real-world environments + synthetic flywheel & $\circ$ & $\bullet$ & $\odot$ \\
daVinci-Dev~\cite{zeng2026davinci} & SWE & 2 & GitHub PR + synthesized / executable trajectories & $\circ$ & $\bullet$ & $\odot$ \\
Composer 2~\cite{research2026composer2technicalreport} & SWE & 2 & Code + Cursor environments & $\circ$ & $\bullet$ & $\odot$ \\
SLAI T-Rex~\cite{li2026slaitrexfullparameterposttraining} & Operations Research & -- & OR resources + solver-verified synthetic & $\odot$ & $\odot$ & $\bullet$ \\
MidTool-Mix~\cite{jiang2026midtoolmidtrainingdatasynthesis} & General Tool Use & 1 & Web, PDF, code, tool artifacts + synthesized trajectories & $\odot$ & $\bullet$ & $\bullet$ \\
DataMind~\cite{qiao2025datamind} & Data Analytics & -- & Kaggle / BIRD~\cite{li2023bird} / OmniSQL + synthesized trajectories & $\bullet$ & $\bullet$ & -- \\
\midrule
\textbf{Ours} & \begin{tabular}{@{}c@{}}\textbf{Agentic}\\\textbf{Data Science}\end{tabular} & \textbf{2} & \begin{tabular}{@{}l@{}}\textbf{Kaggle / DataMind}\\\textbf{DeepAnalyse}\end{tabular} & \textbf{$\bullet$} & \textbf{$\bullet$} & \textbf{$\bullet$} \\
\bottomrule
\end{tabularx}
\vspace{2pt}
{\footnotesize \emph{Note:} $\circ$ low/none, $\odot$ partial, $\bullet$ high, and -- denotes not applicable. }
\caption{\small Comparison of representative continual pre-training and adjacent data-agent training work. }
\label{tab:agentic-cpt-related-work}
\end{table}

\section{Conclusion}
In this paper, we developed a two-stage Agentic CPT approach for learning data-analysis knowledge and tool interaction before SFT and RL. CPT1 uses analysis code and associated data to construct task environments and capability cards that connect analysis questions with data semantics, computational procedures, and verification. CPT2 reuses queries and environments to generate interaction trajectories. Evaluations on Qwen3.5-4B and Qwen3.5-9B show improvements over the corresponding no-CPT training paths on DABStep and CoDA-Bench after both SFT and RL. The results support using analysis knowledge and execution records as CPT materials to improve subsequent training of data-science agents.

\bibliographystyle{abbrvnat}
\begingroup
\let\originalbibitem\bibitem
\renewcommand{\bibitem}[2][]{%
  \par\ifstrequal{#2}{inclusionai2026lemondecider}{\color{blue}}{\normalcolor}%
  \originalbibitem[#1]{#2}}
\bibliography{reference}

@inproceedings{yao2023react,
  title={{ReAct}: Synergizing Reasoning and Acting in Language Models},
  author={Yao, Shunyu and Zhao, Jeffrey and Yu, Dian and Du, Nan and Shafran, Izhak and Narasimhan, Karthik and Cao, Yuan},
  booktitle={International Conference on Learning Representations},
  year={2023},
  url={https://openreview.net/forum?id=WE_vluYUL-X}
}

@inproceedings{toolformer,
  title={{Toolformer}: Language Models Can Teach Themselves to Use Tools},
  author={Schick, Timo and Dwivedi-Yu, Jane and Dess{\`i}, Roberto and Raileanu, Roberta and Lomeli, Maria and Hambro, Eric and Zettlemoyer, Luke and Cancedda, Nicola and Scialom, Thomas},
  booktitle={Advances in Neural Information Processing Systems},
  volume={36},
  pages={68539--68551},
  year={2023},
  doi={10.52202/075280-2997},
  url={https://proceedings.neurips.cc/paper_files/paper/2023/hash/d842425e4bf79ba039352da0f658a906-Abstract-Conference.html}
}

@article{flanv2,
  title={Scaling Instruction-Finetuned Language Models},
  author={Chung, Hyung Won and Hou, Le and Longpre, Shayne and Zoph, Barret and Tay, Yi and Fedus, William and Li, Yunxuan and Wang, Xuezhi and Dehghani, Mostafa and Brahma, Siddhartha and others},
  journal={Journal of Machine Learning Research},
  volume={25},
  number={70},
  pages={1--53},
  year={2024},
  url={https://www.jmlr.org/papers/v25/23-0870.html}
}

@inproceedings{RLHF2022,
  title={Training Language Models to Follow Instructions with Human Feedback},
  author={Ouyang, Long and Wu, Jeffrey and Jiang, Xu and Almeida, Diogo and Wainwright, Carroll and Mishkin, Pamela and Zhang, Chong and Agarwal, Sandhini and Slama, Katarina and Ray, Alex and others},
  booktitle={Advances in Neural Information Processing Systems},
  volume={35},
  pages={27730--27744},
  year={2022},
  doi={10.52202/068431-2011},
  url={https://proceedings.neurips.cc/paper_files/paper/2022/hash/b1efde53be364a73914f58805a001731-Abstract-Conference.html}
}

@inproceedings{gururangan2020don,
  title={Don't Stop Pretraining: Adapt Language Models to Domains and Tasks},
  author={Gururangan, Suchin and Marasovi{\'c}, Ana and Swayamdipta, Swabha and Lo, Kyle and Beltagy, Iz and Downey, Doug and Smith, Noah A.},
  booktitle={Proceedings of the 58th Annual Meeting of the Association for Computational Linguistics},
  pages={8342--8360},
  publisher={Association for Computational Linguistics},
  year={2020},
  doi={10.18653/v1/2020.acl-main.740},
  url={https://aclanthology.org/2020.acl-main.740/}
}

@inproceedings{ke2023continual,
  title={Continual Pre-training of Language Models},
  author={Ke, Zixuan and Shao, Yijia and Lin, Haowei and Konishi, Tatsuya and Kim, Gyuhak and Liu, Bing},
  booktitle={International Conference on Learning Representations},
  year={2023},
  url={https://openreview.net/forum?id=m_GDIItaI3o}
}

@inproceedings{agentfounder2025,
  title={Scaling Agents via Continual Pre-training},
  author={Su, Liangcai and Zhang, Zhen and Li, Guangyu and Chen, Zhuo and Wang, Chenxi and Song, Maojia and Wang, Xinyu and Li, Kuan and Wu, Jialong and Chen, Xuanzhong and Qiao, Zile and Zhang, Zhongwang and Yin, Huifeng and Cai, Shihao and Fang, Runnan and Tao, Zhengwei and Yin, Wenbiao and Ye, Rui and Jiang, Yong and Zhang, Ningyu and Xie, Pengjun and Huang, Fei and Ye, Kai and Tu, Kewei and Qian, Chenxiong and Zhou, Jingren},
  booktitle={International Conference on Learning Representations},
  pages={22634--22659},
  year={2026},
  url={https://proceedings.iclr.cc/paper_files/paper/2026/hash/26c806d4064fe68e3fb688bb838672fb-Abstract-Conference.html}
}

@misc{colle2025jupyteragentdataset,
  title={{Jupyter Agent Dataset}},
  author={Colle, Baptiste and Yukhymenko, Hanna and von Werra, Leandro},
  year={2025},
  howpublished={{Hugging Face}},
  url={https://huggingface.co/datasets/jupyter-agent/jupyter-agent-dataset},
  note={Dataset}
}

@inproceedings{zeng2026davinci,
  title={{daVinci-Dev}: Agent-native Mid-training for Software Engineering},
  author={Zeng, Ji and Fu, Dayuan and Mi, Tiantian and Yumin, Zhuang and Huang, Yaxing and Li, Xuefeng and Ye, Lyumanshan and Xie, Muhang and Hua, Qishuo and Huang, Zhen and Jiang, Mohan and Wang, Hanning and Lin, Jifan and Xiao, Yang and Sun, Jie and Wu, Yunze and Liu, Pengfei},
  booktitle={Proceedings of the 43rd International Conference on Machine Learning},
  volume={306},
  series={Proceedings of Machine Learning Research},
  pages={153265--153282},
  publisher={PMLR},
  year={2026},
  url={https://proceedings.mlr.press/v306/zeng26d.html}
}

@misc{team2025tongyi,
  title={{Tongyi DeepResearch} Technical Report},
  author={{Tongyi DeepResearch Team} and Li, Baixuan and Zhang, Bo and Zhang, Dingchu and Huang, Fei and Li, Guangyu and Chen, Guoxin and Yin, Huifeng and Wu, Jialong and Zhou, Jingren and others},
  year={2025},
  howpublished={{arXiv} preprint {arXiv}:2510.24701},
  eprint={2510.24701},
  archivePrefix={arXiv},
  primaryClass={cs.CL},
  doi={10.48550/arXiv.2510.24701},
  url={https://arxiv.org/abs/2510.24701}
}

@inproceedings{jing2024dsbench,
  title={{DSBench}: How Far Are Data Science Agents from Becoming Data Science Experts?},
  author={Jing, Liqiang and Huang, Zhehui and Wang, Xiaoyang and Yao, Wenlin and Yu, Wenhao and Ma, Kaixin and Zhang, Hongming and Du, Xinya and Yu, Dong},
  booktitle={International Conference on Learning Representations},
  year={2025},
  url={https://proceedings.iclr.cc/paper_files/paper/2025/hash/50e9ad960ae78b741a6b4fea533f2eaf-Abstract-Conference.html}
}

@misc{egg2025dabstep,
  title={{DABstep}: Data Agent Benchmark for Multi-step Reasoning},
  author={Egg, Alex and Iglesias Goyanes, Martin and Kingma, Friso and Mora, Andreu and von Werra, Leandro and Wolf, Thomas},
  year={2025},
  howpublished={{arXiv} preprint {arXiv}:2506.23719},
  eprint={2506.23719},
  archivePrefix={arXiv},
  primaryClass={cs.LG},
  doi={10.48550/arXiv.2506.23719},
  url={https://arxiv.org/abs/2506.23719}
}

@inproceedings{zhang2026codabench,
  title={{CoDA-Bench}: Can Code Agents Handle Data-Intensive Tasks?},
  author={Zhang, Yuxin and Fan, Ju and Fan, Meihao and Zhang, Shaolei and Du, Xiaoyong},
  booktitle={Proceedings of the 43rd International Conference on Machine Learning},
  volume={306},
  series={Proceedings of Machine Learning Research},
  pages={155258--155294},
  publisher={PMLR},
  year={2026},
  url={https://proceedings.mlr.press/v306/zhang26ar.html}
}

@inproceedings{shu2026darebench,
  title={{DARE-bench}: Evaluating Modeling and Instruction Fidelity of {LLMs} in Data Science},
  author={Shu, Fan and Wang, Yite and Wu, Ruofan and Liu, Boyi and Yao, Zhewei and He, Yuxiong and Yan, Feng},
  booktitle={International Conference on Learning Representations},
  pages={152229--152262},
  year={2026},
  url={https://proceedings.iclr.cc/paper_files/paper/2026/hash/f72d4fdfd5eb425cd81df9fe6272a533-Abstract-Conference.html}
}

@inproceedings{qiao2025datamind,
  title={Scaling Generalist Data-Analytic Agents},
  author={Qiao, Shuofei and Zhao, Yanqiu and Qiu, Zhisong and Wang, Xiaobin and Zhang, Jintian and Bin, Zhao and Zhang, Ningyu and Jiang, Yong and Xie, Pengjun and Huang, Fei and others},
  booktitle={International Conference on Learning Representations},
  pages={14942--14971},
  year={2026},
  url={https://proceedings.iclr.cc/paper_files/paper/2026/hash/193cfa5ed44972ebcdac6d8516535b9c-Abstract-Conference.html}
}

@inproceedings{liu2025midtraining,
  title={Midtraining Bridges Pretraining and Posttraining Distributions},
  author={Liu, Emmy and Neubig, Graham and Xiong, Chenyan},
  booktitle={Proceedings of the 43rd International Conference on Machine Learning},
  volume={306},
  series={Proceedings of Machine Learning Research},
  pages={77887--77912},
  publisher={PMLR},
  year={2026},
  url={https://proceedings.mlr.press/v306/liu26cz.html}
}

@misc{jiang2026midtoolmidtrainingdatasynthesis,
  title={{MidTool}: Mid-training Data Synthesis for Agentic Tool Use},
  author={Jiang, Fengqing and Wang, Yite and Liu, Boyi and Wang, Zhaoyang and Xu, Canwen and Yao, Zhewei and Poovendran, Radha and He, Yuxiong},
  year={2026},
  howpublished={{arXiv} preprint {arXiv}:2608.20314},
  eprint={2608.20314},
  archivePrefix={arXiv},
  primaryClass={cs.AI},
  doi={10.48550/arXiv.2608.20314},
  url={https://arxiv.org/abs/2608.20314}
}

@misc{research2026composer2technicalreport,
  title={{Composer 2} Technical Report},
  author={{Cursor Research}},
  year={2026},
  howpublished={{arXiv} preprint {arXiv}:2603.24477},
  eprint={2603.24477},
  archivePrefix={arXiv},
  primaryClass={cs.SE},
  doi={10.48550/arXiv.2603.24477},
  url={https://arxiv.org/abs/2603.24477}
}

@misc{li2026slaitrexfullparameterposttraining,
  title={{SLAI T-Rex}: Full-Parameter Post-training of the {DeepSeek-V4} Family on {Ascend SuperPOD}},
  author={Dongfang Li and Xiaodong Luo and Ruoyu Sun and Xuhui Chen and Linyuan Qiu and Jian Meng and Zhengxuan Lu and Yiting Wang and Yucheng Xie and Tao Guo and others},
  year={2026},
  howpublished={{arXiv} preprint {arXiv}:2607.20145},
  eprint={2607.20145},
  archivePrefix={arXiv},
  primaryClass={cs.CL},
  doi={10.48550/arXiv.2607.20145},
  url={https://arxiv.org/abs/2607.20145}
}

@misc{sun2026sptskillspretrainingdata,
  title={{SPT}: Skills as Pre-Training Data for Agentic Language Models},
  author={Sun, Yufei and Li, Yudong and Cheng, Yiming},
  year={2026},
  howpublished={{arXiv} preprint {arXiv}:2608.26563},
  eprint={2608.26563},
  archivePrefix={arXiv},
  primaryClass={cs.CL},
  doi={10.48550/arXiv.2608.26563},
  url={https://arxiv.org/abs/2608.26563}
}

@misc{lei2026state2stateenvironmentderivedmidtrainingllm,
  title={{State2State}: Environment-Derived Mid-Training for {LLM} Agents},
  author={Lei, Xuanyu and Zhu, Yiqi and Li, Chenliang and Liu, Kaiming and Li, Peng and Yan, Ming and Ye, Jieping and Zhang, Ya-Qin and Liu, Yang},
  year={2026},
  howpublished={{arXiv} preprint {arXiv}:2608.04934},
  eprint={2608.04934},
  archivePrefix={arXiv},
  primaryClass={cs.CL},
  doi={10.48550/arXiv.2608.04934},
  url={https://arxiv.org/abs/2608.04934}
}

@inproceedings{rahman2026dsagentbenchagentsautomateendtoend,
  title={{DSAgentBench}: Can Agents Automate End-to-End Data-Science Workflows in Real Computer Environments?},
  author={Rahman, Mizanur and Islam, Mohammed Saidul and Mahbub, Ridwan and Laskar, Md Tahmid Rahman and Joty, Shafiq and Prince, Enamul Hoque},
  booktitle={Proceedings of the 2026 Conference on Empirical Methods in Natural Language Processing},
  pages={2517--2540},
  publisher={Association for Computational Linguistics},
  year={2026},
  url={https://aclanthology.org/2026.emnlp-main.107/}
}

@misc{li2026dataspacebenchmarkingdataagents,
  title={{DataSpace}: Benchmarking Data Agents for Verifiable Analytics over Heterogeneous Workspaces},
  author={Li, Boyan and Liang, Zhuowen and Xie, Yupeng and Lin, Xiaotian and Luo, Tianqi and Liu, Xinyu and Zhu, Yizhang and Peng, Zhangyang and Li, Yuan and Zhang, Zhengxuan and others},
  year={2026},
  howpublished={{arXiv} preprint {arXiv}:2608.03451},
  eprint={2608.03451},
  archivePrefix={arXiv},
  primaryClass={cs.AI},
  doi={10.48550/arXiv.2608.03451},
  url={https://arxiv.org/abs/2608.03451}
}

@inproceedings{zhang2026dibenchsystematicallygeneratingindomain,
  title={{DI}-Bench: Systematically Generating In-Domain Data Intelligence Benchmarks for Enterprise Agents},
  author={Zhang, Jiangyun and Surrao, Kristen and Nitayanont, Torpong and Zhang, Yupei and Singh, Roopali and Chen, Zhiyu and Huang, Julia and Tang, Zhou and Akbar, Shayan Ali and Alonso, Omar and others},
  booktitle={Proceedings of the 2026 Conference on Empirical Methods in Natural Language Processing: Industry Track},
  pages={3095--3113},
  publisher={Association for Computational Linguistics},
  year={2026},
  url={https://aclanthology.org/2026.emnlp-industry.183/}
}

@misc{gupta2023continual,
  title={Continual Pre-Training of Large Language Models: How to (re)warm your model?},
  author={Gupta, Kshitij and Th{\'e}rien, Benjamin and Ibrahim, Adam and Richter, Mats L. and Anthony, Quentin and Belilovsky, Eugene and Rish, Irina and Lesort, Timoth{\'e}e},
  year={2023},
  howpublished={{arXiv} preprint {arXiv}:2308.04014},
  eprint={2308.04014},
  archivePrefix={arXiv},
  doi={10.48550/arXiv.2308.04014},
  url={https://arxiv.org/abs/2308.04014}
}

@misc{parmar2024reuse,
  title={Reuse, Don't Retrain: A Recipe for Continued Pretraining of Language Models},
  author={Parmar, Jupinder and Satheesh, Sanjev and Patwary, Mostofa and Shoeybi, Mohammad and Catanzaro, Bryan},
  year={2024},
  howpublished={{arXiv} preprint {arXiv}:2407.07263},
  eprint={2407.07263},
  archivePrefix={arXiv},
  doi={10.48550/arXiv.2407.07263},
  url={https://arxiv.org/abs/2407.07263}
}

@inproceedings{guo2024dsagent,
  title={{DS-Agent}: Automated Data Science by Empowering Large Language Models with Case-Based Reasoning},
  author={Guo, Siyuan and Deng, Cheng and Wen, Ying and Chen, Hechang and Chang, Yi and Wang, Jun},
  booktitle={Proceedings of the 41st International Conference on Machine Learning},
  volume={235},
  series={Proceedings of Machine Learning Research},
  pages={16813--16848},
  publisher={PMLR},
  year={2024},
  url={https://proceedings.mlr.press/v235/guo24b.html}
}

@inproceedings{hong2024datainterpreter,
  title={Data Interpreter: An {LLM} Agent for Data Science},
  author={Hong, Sirui and Lin, Yizhang and Liu, Bang and Liu, Bangbang and Wu, Binhao and Zhang, Ceyao and Li, Danyang and Chen, Jiaqi and Zhang, Jiayi and Wang, Jinlin and others},
  booktitle={Findings of the Association for Computational Linguistics: {ACL} 2025},
  pages={19796--19821},
  publisher={Association for Computational Linguistics},
  year={2025},
  doi={10.18653/v1/2025.findings-acl.1016},
  url={https://aclanthology.org/2025.findings-acl.1016/}
}

@inproceedings{zhang2025deepanalyze,
  title={{DeepAnalyze}: Agentic Large Language Models for Autonomous Data Science},
  author={Zhang, Shaolei and Fan, Ju and Fan, Meihao and Liu, Yizhe and Zhang, Yuxin and Du, Xiaoyong},
  booktitle={Proceedings of the 43rd International Conference on Machine Learning},
  volume={306},
  series={Proceedings of Machine Learning Research},
  pages={155234--155257},
  publisher={PMLR},
  year={2026},
  url={https://proceedings.mlr.press/v306/zhang26aq.html}
}

@inproceedings{qin2023toolllm,
  title={{ToolLLM}: Facilitating Large Language Models to Master 16000+ Real-world {APIs}},
  author={Qin, Yujia and Liang, Shihao and Ye, Yining and Zhu, Kunlun and Yan, Lan and Lu, Yaxi and Lin, Yankai and Cong, Xin and Tang, Xiangru and Qian, Bill and others},
  booktitle={International Conference on Learning Representations},
  year={2024},
  url={https://proceedings.iclr.cc/paper_files/paper/2024/hash/28e50ee5b72e90b50e7196fde8ea260e-Abstract-Conference.html}
}

@inproceedings{liu2024toolace,
  title={{ToolACE}: Winning the Points of {LLM} Function Calling},
  author={Liu, Weiwen and Huang, Xu and Zeng, Xingshan and Hao, Xinlong and Yu, Shuai and Li, Dexun and Wang, Shuai and Gan, Weinan and Liu, Zhengying and Yu, Yuanqing and others},
  booktitle={International Conference on Learning Representations},
  year={2025},
  url={https://proceedings.iclr.cc/paper_files/paper/2025/hash/663865ea167425c6c562cb0b6bcf76c7-Abstract-Conference.html}
}

@inproceedings{lai2022ds1000,
  title={{DS-1000}: A Natural and Reliable Benchmark for Data Science Code Generation},
  author={Lai, Yuhang and Li, Chengxi and Wang, Yiming and Zhang, Tianyi and Zhong, Ruiqi and Zettlemoyer, Luke and Yih, Wen-Tau and Fried, Daniel and Wang, Sida and Yu, Tao},
  booktitle={Proceedings of the 40th International Conference on Machine Learning},
  volume={202},
  series={Proceedings of Machine Learning Research},
  pages={18319--18345},
  publisher={PMLR},
  year={2023},
  url={https://proceedings.mlr.press/v202/lai23b.html}
}

@inproceedings{hu2024infiagent,
  title={{InfiAgent-DABench}: Evaluating Agents on Data Analysis Tasks},
  author={Hu, Xueyu and Zhao, Ziyu and Wei, Shuang and Chai, Ziwei and Ma, Qianli and Wang, Guoyin and Wang, Xuwu and Su, Jing and Xu, Jingjing and Zhu, Ming and others},
  booktitle={Proceedings of the 41st International Conference on Machine Learning},
  volume={235},
  series={Proceedings of Machine Learning Research},
  pages={19544--19572},
  publisher={PMLR},
  year={2024},
  url={https://proceedings.mlr.press/v235/hu24s.html}
}

@misc{peng2026trajlong,
  title={{TrajLong: Co-Designing Agentic and Long-Context Supervision for Mid-Training}},
  author={Peng, Miao and Zhang, Qintong and Chen, Nuo and Li, Yuhan and Yan, Guochen and Gu, Xinran and Wu, Hongqiu and Wang, Hai and Huang, Lydell and Zhang, Wentao and others},
  year={2026},
  howpublished={{arXiv} preprint {arXiv}:2610.04973},
  eprint={2610.04973},
  archivePrefix={arXiv},
  doi={10.48550/arXiv.2610.04973},
  url={https://arxiv.org/abs/2610.04973}
}

@misc{qiu2026datacope,
  title={{Unsupervised Skill Discovery for Agentic Data Analysis}},
  author={Qiu, Zhisong and Song, Kangqi and Tang, Shengwei and Qiao, Shuofei and Liang, Lei and Chen, Huajun and Deng, Shumin},
  year={2026},
  howpublished={{arXiv} preprint {arXiv}:2606.06416},
  eprint={2606.06416},
  archivePrefix={arXiv},
  doi={10.48550/arXiv.2606.06416},
  url={https://arxiv.org/abs/2606.06416}
}

@misc{wang2026chartsepistemic,
  title={{Charts as Epistemic Actions for Experience-Driven Agentic Data Analysis}},
  author={Wang, Xinzhe and Weng, Xudong and Li, Zang and Zhang, Shaolei},
  year={2026},
  howpublished={{arXiv} preprint {arXiv}:2610.30072},
  eprint={2610.30072},
  archivePrefix={arXiv},
  url={https://arxiv.org/abs/2610.30072}
}

@misc{li2026silentfailures,
  title={{The Silent Failures in Agentic Data Science}},
  author={Li, Xue and Xia, Hongqian and Gomm, Daniel and Santos, Aécio and Wolff, Cornelius and Hulsebos, Madelon},
  year={2026},
  howpublished={{arXiv} preprint {arXiv}:2610.14115},
  eprint={2610.14115},
  archivePrefix={arXiv},
  doi={10.48550/arXiv.2610.14115},
  url={https://arxiv.org/abs/2610.14115}
}

@inproceedings{liu2024apigen,
  title={{APIGen: Automated PIpeline for Generating Verifiable and Diverse Function-Calling Datasets}},
  author={Liu, Zuxin and Hoang, Thai and Zhang, Jianguo and Zhu, Ming and Lan, Tian and Kokane, Shirley and Tan, Juntao and Yao, Weiran and Liu, Zhiwei and Feng, Yihao and others},
  booktitle={Advances in Neural Information Processing Systems},
  volume={37},
  pages={54463--54482},
  year={2024},
  doi={10.52202/079017-1725},
  url={https://proceedings.neurips.cc/paper_files/paper/2024/file/61cce86d180b1184949e58939c4f983d-Paper-Datasets_and_Benchmarks_Track.pdf}
}

@inproceedings{prabhakar2025apigenmt,
  title={{APIGen-MT: Agentic Pipeline for Multi-Turn Data Generation via Simulated Agent-Human Interplay}},
  author={Prabhakar, Akshara and Liu, Zuxin and Zhu, Ming and Zhang, Jianguo and Awalgaonkar, Tulika Manoj and Wang, Shiyu and Liu, Zhiwei and Chen, Haolin and Hoang, Thai and Niebles, Juan Carlos and others},
  booktitle={Advances in Neural Information Processing Systems},
  volume={38},
  year={2025},
  doi={10.52202/085713-2184},
  url={https://proceedings.neurips.cc/paper_files/paper/2025/file/5e3661f7fe4c8ac5652d62eb3d3c96ea-Paper-Datasets_and_Benchmarks_Track.pdf}
}

@inproceedings{xu2026toucan,
  title={{TOUCAN}: Synthesizing 1.5{M} Tool-Agentic Data from Real-World {MCP} Environments},
  author={Xu, Zhangchen and Soria, Adriana Meza and Tan, Shawn and Roy, Anurag and Agrawal, Ashish Sunil and Poovendran, Radha and Panda, Rameswar},
  booktitle={Proceedings of the 2026 Conference on Empirical Methods in Natural Language Processing},
  pages={18842--18872},
  publisher={Association for Computational Linguistics},
  year={2026},
  doi={10.18653/2026.emnlp-main.809},
  url={https://aclanthology.org/2026.emnlp-main.809/}
}

@inproceedings{wang2025openhands,
  title={{OpenHands: An Open Platform for AI Software Developers as Generalist Agents}},
  author={Wang, Xingyao and Li, Boxuan and Song, Yufan and Xu, Frank F and Tang, Xiangru and Zhuge, Mingchen and Pan, Jiayi and Song, Yueqi and Li, Bowen and Singh, Jaskirat and others},
  booktitle={International Conference on Learning Representations},
  pages={65882--65919},
  year={2025},
  url={https://proceedings.iclr.cc/paper_files/paper/2025/file/a4b6ad6b48850c0c331d1259fc66a69c-Paper-Conference.pdf}
}

@inproceedings{agarwal2024onpolicy,
  title={On-Policy Distillation of Language Models: Learning from Self-Generated Mistakes},
  author={Agarwal, Rishabh and Vieillard, Nino and Zhou, Yongchao and Stanczyk, Piotr and Ramos, Sabela and Geist, Matthieu and Bachem, Olivier},
  booktitle={International Conference on Learning Representations},
  year={2024},
  url={https://openreview.net/forum?id=3zKtaqxLhW}
}

@misc{kagglemetakaggle,
  author={Risdal, Megan and Bozsolik, Timo},
  title={{Meta Kaggle}},
  howpublished={Kaggle dataset},
  year={2022},
  doi={10.34740/KAGGLE/DS/9},
  url={https://www.kaggle.com/datasets/kaggle/meta-kaggle},
  note={Accessed 18 November 2026}
}

@misc{kagglemetakagglecode,
  author={Plotts, Jim and Risdal, Megan},
  title={{Meta Kaggle Code}},
  howpublished={Kaggle dataset},
  year={2023},
  doi={10.34740/KAGGLE/DS/3240808},
  url={https://www.kaggle.com/datasets/kaggle/meta-kaggle-code},
  note={Accessed 18 November 2026}
}

@misc{githubplatform,
  author={{GitHub}},
  title={{GitHub}},
  url={https://github.com/},
  year={n.d.},
  note={Accessed 18 November 2026}
}

@article{lu2025onpolicydistillation,
  author = {Kevin Lu and {Thinking Machines Lab}},
  title = {{On-Policy Distillation}},
  journal = {Thinking Machines Lab: Connectionism},
  year = {2025},
  doi = {10.64434/tml.20251026},
  url = {https://thinkingmachines.ai/blog/on-policy-distillation/}
}

@inproceedings{hendrycks2021math,
  author = {Dan Hendrycks and Collin Burns and Saurav Kadavath and Akul Arora and Steven Basart and Eric Tang and Dawn Song and Jacob Steinhardt},
  title = {Measuring Mathematical Problem Solving With the {MATH} Dataset},
  booktitle = {Proceedings of the Neural Information Processing Systems Track on Datasets and Benchmarks},
  year = {2021},
  url = {https://datasets-benchmarks-proceedings.neurips.cc/paper_files/paper/2021/hash/be83ab3ecd0db773eb2dc1b0a17836a1-Abstract-round2.html}
}

@inproceedings{lightman2024math500,
  author = {Hunter Lightman and Vineet Kosaraju and Yuri Burda and Harrison Edwards and Bowen Baker and Teddy Lee and Jan Leike and John Schulman and Ilya Sutskever and Karl Cobbe},
  title = {Let's Verify Step by Step},
  booktitle = {International Conference on Learning Representations},
  year = {2024},
  url = {https://proceedings.iclr.cc/paper_files/paper/2024/hash/aca97732e30bcf1303bc22ac3924fd16-Abstract-Conference.html}
}

@article{chen2021humaneval,
  author = {Mark Chen and Jerry Tworek and Heewoo Jun and Qiming Yuan and {Ponde de Oliveira Pinto}, Henrique and Jared Kaplan and Harri Edwards and Yuri Burda and Nicholas Joseph and Greg Brockman and Alex Ray and Raul Puri and Gretchen Krueger and Michael Petrov and Heidy Khlaaf and Girish Sastry and Pamela Mishkin and Brooke Chan and Scott Gray and Nick Ryder and Mikhail Pavlov and Alethea Power and Lukasz Kaiser and Mohammad Bavarian and Clemens Winter and Philippe Tillet and Felipe Petroski Such and Dave Cummings and Matthias Plappert and Fotios Chantzis and Elizabeth Barnes and Ariel Herbert-Voss and William Hebgen Guss and Alex Nichol and Alex Paino and Nikolas Tezak and Jie Tang and Igor Babuschkin and Suchir Balaji and Shantanu Jain and William Saunders and Christopher Hesse and Andrew N. Carr and Jan Leike and Josh Achiam and Vedant Misra and Evan Morikawa and Alec Radford and Matthew Knight and Miles Brundage and Mira Murati and Katie Mayer and Peter Welinder and Bob McGrew and Dario Amodei and Sam McCandlish and Ilya Sutskever and Wojciech Zaremba},
  title = {Evaluating Large Language Models Trained on Code},
  journal = {arXiv preprint arXiv:2107.03374},
  year = {2021},
  url = {https://arxiv.org/abs/2107.03374}
}

@inproceedings{rein2024gpqa,
  author = {David Rein and Betty Li Hou and {Cooper Stickland}, Asa and Jackson Petty and Richard Yuanzhe Pang and Julien Dirani and Julian Michael and Samuel R. Bowman},
  title = {{GPQA}: A Graduate-Level Google-Proof {Q\&A} Benchmark},
  booktitle = {Conference on Language Modeling},
  year = {2024},
  url = {https://openreview.net/forum?id=Ti67584b98}
}

@article{austin2021mbpp,
  author = {Jacob Austin and Augustus Odena and Maxwell Nye and Maarten Bosma and Henryk Michalewski and David Dohan and Ellen Jiang and Carrie Cai and Michael Terry and Quoc Le and Charles Sutton},
  title = {Program Synthesis with Large Language Models},
  journal = {arXiv preprint arXiv:2108.07732},
  year = {2021},
  url = {https://arxiv.org/abs/2108.07732}
}

@inproceedings{hendrycks2021mmlu,
  author = {Dan Hendrycks and Collin Burns and Steven Basart and Andy Zou and Mantas Mazeika and Dawn Song and Jacob Steinhardt},
  title = {Measuring Massive Multitask Language Understanding},
  booktitle = {International Conference on Learning Representations},
  year = {2021},
  url = {https://openreview.net/forum?id=d7KBjmI3GmQ}
}

@inproceedings{suzgun2023bbh,
  author = {Mirac Suzgun and Nathan Scales and Nathanael Sch{\"a}rli and Sebastian Gehrmann and Yi Tay and Hyung Won Chung and Aakanksha Chowdhery and Quoc Le and Ed Chi and Denny Zhou and Jason Wei},
  title = {Challenging {BIG}-Bench Tasks and Whether Chain-of-Thought Can Solve Them},
  booktitle = {Findings of the Association for Computational Linguistics: ACL 2023},
  pages = {13003--13051},
  year = {2023},
  doi = {10.18653/v1/2023.findings-acl.824},
  url = {https://aclanthology.org/2023.findings-acl.824/}
}

@inproceedings{li2023bird,
  author = {Jinyang Li and Binyuan Hui and Ge Qu and Jiaxi Yang and Binhua Li and Bowen Li and Bailin Wang and Bowen Qin and Ruiying Geng and Nan Huo and Xuanhe Zhou and Chenhao Ma and Guoliang Li and Kevin C. C. Chang and Fei Huang and Reynold Cheng and Yongbin Li},
  title = {Can {LLM} Already Serve as A Database Interface? A {BIg} Bench for Large-Scale Database Grounded {Text-to-SQLs}},
  booktitle = {Advances in Neural Information Processing Systems},
  volume = {36},
  year = {2023},
  doi = {10.52202/075280-1835},
  url = {https://papers.neurips.cc/paper_files/paper/2023/hash/83fc8fab1710363050bbd1d4b8cc0021-Abstract-Datasets_and_Benchmarks.html}
}

@misc{inclusionai2026lemondecider,
  author = {{inclusionAI}},
  title  = {{LemonDecider} 4B},
  year   = {2026},
  note   = {Model weights and inference code},
  url    = {https://huggingface.co/inclusionAI/LemonDecider}
}

@misc{almeida2026jev,
  author       = {Almeida, Diogo},
  title        = {Introducing {System One Models} \& {Jev}},
  year         = {2026},
  month        = sep,
  howpublished = {TypeSafe AI Blog},
  url          = {https://typesafe.ai/blog/introducing-system-one-models-and-jev}
}
\endgroup

\appendix
\clearpage
\section{Training and Evaluation Details}\label{app:experimental-details}
\subsection{Training Setup}
Table~\ref{tab:app-training-details} summarizes the default settings for CPT1, CPT2, and SFT. Mathematics and code make up 20\% of the CPT1 mixture. We used SWIFT for CPT and SFT, Verl for GRPO, and vLLM for inference with no-thinking mode.

\begin{table}[H]
  \centering\small
  \caption{Default training configurations for CPT and SFT.}
  \label{tab:app-training-details}
  \begin{tabularx}{0.79\linewidth}{@{}>{\raggedright\arraybackslash}Xrrr@{}}
    \toprule
    \textbf{Stage} & \textbf{Context length} & \textbf{Learning rate} & \textbf{Epochs} \\
    \midrule
    CPT1 & 16K & $1\times10^{-5}$ & 1 \\
    CPT2 & 32K & $1\times10^{-5}$ & 2 \\
    SFT & 32K & $5\times10^{-6}$ & 3 \\
    \bottomrule
  \end{tabularx}
\end{table}

Each CPT1 card contains the question, a summary of the data environment, and the evidence needed for the analysis. Depending on the card type, the sequence also includes code, intermediate results, an answer, or feedback from executing the code. We omit the full prompt used to generate the card. Each CPT2 sequence begins with the query and its data context, followed by tool calls and their outputs in execution order. A completed trajectory includes the final answer. A repair segment can end once the corrected step has been verified. Both CPT stages use next-token prediction over the full sequence, including tool outputs when present.

For the 4B single-stage ablations, we compare training without replay, with SFT replay, and with on-policy distillation (OPD). The two replay methods use the same queries. SFT replay uses a fixed teacher demonstration for each query. Under OPD, the student generates its own response, and the Qwen3.5-4B teacher provides next-token supervision conditioned on the student's preceding tokens.

At both model sizes, we apply group relative policy optimization (GRPO) in verl to the SFT checkpoints with and without prior Agentic CPT. We draw queries from the pool used to construct CPT2 trajectories and sample eight rollouts per query in an OpenHands environment with access to the task’s input files. A rollout receives a reward of 1 if its final answer matches the reference answer and 0 otherwise. We train for 40 policy updates.

\subsection{Evaluation Protocol}
For the 4B and 9B results in Table~\ref{tab:main-data-agent-results}, we evaluate each checkpoint on each benchmark with temperature set to 1. Within each benchmark, all checkpoints use the same tasks, tool interface, and scoring procedure in the OpenHands-based harness.

For DABStep~\cite{egg2025dabstep}, we report the percentage of the 321 Hard tasks evaluated in this study for which our local implementation of the benchmark scorer accepted the final answer. For CoDA-Bench~\cite{zhang2026codabench}, we compute Discovery Accuracy (DA) and Execution Accuracy (EA) separately over all 119 Hard tasks. A task counts toward DA if the agent accesses every required file, even if it also opens other files. For EA, we check the final answer against the reference on every task, regardless of which files the agent accesses.

\section{Data Grounding and Feedback-Guided Execution}
\label{app:supplementary-results}
\label{app:general-capability}

\subsection{Data Grounding under Perturbations}
\label{sec:data-grounding}
We use two input conditions on CoDA-Bench Hard to examine where CPT1 helps a data-science agent. In Table~\ref{tab:grounding-diagnostic}, we compare two Qwen3.5-4B checkpoints trained with CPT2 and SFT, one of which also underwent CPT1. In the perturbed condition, we keep the analysis task fixed but rename files, replace field names with aliases, and convert units. We measure whether the agent can still locate all required files and whether it returns the correct answer. In the oracle-file condition, we supply the required files directly and score the answer. This lets us examine how well each model uses the data once file discovery is complete.

\begin{table}[H]
\centering\small
\caption{CoDA-Bench grounding diagnostic for Qwen3.5-4B.}
\label{tab:grounding-diagnostic}
\begin{tabularx}{\linewidth}{@{}l>{\raggedright\arraybackslash}Xrr@{}}
\toprule
\textbf{Condition} & \textbf{Model setting} & \textbf{DA} & \textbf{EA}\\
\midrule
Standard & Base + CPT2 + SFT & 12.6 & 14.3\\
\midrule
Perturbed & Base & 5.9 & 6.7\\
 & Base + CPT2 + SFT & 11.8 & 13.4\\
 & Base + CPT1 + CPT2 + SFT & \textbf{14.3} & \textbf{16.0}\\
\midrule
Oracle files & Base & -- & 24.4\\
 & Base + CPT2 + SFT & -- & 31.1\\
 & Base + CPT1 + CPT2 + SFT & -- & \textbf{32.8}\\
\bottomrule
\end{tabularx}
\end{table}

On perturbed inputs, the checkpoint trained with CPT1 has higher accuracy on both file discovery and final answers. When both checkpoints receive the required files, the CPT1 checkpoint still leads by 1.7 percentage points in execution accuracy. Its advantage therefore extends to answering questions from the supplied data. This is consistent with how CPT1 cards represent an analysis: they specify both the calculation and the conditions its inputs must satisfy.

\subsection{Feedback-Conditioned Execution and Recovery}
\label{sec:feedback-recovery}
\label{app:recovery-details}
To test how CPT2 affects recovery after an error, we resume two Qwen3.5-4B checkpoints from the same 300 error states, with 100 each for field errors, execution failures, and empty results. Both checkpoints underwent CPT1 and SFT, and one also underwent CPT2 before SFT. Starting from the same execution history and tool feedback lets us compare how the checkpoints respond to a given error, independently of how often they would encounter it on their own. In Table~\ref{tab:feedback-diagnostic}, we report whether the next action is valid, whether the error is repaired, and whether the continuation passes final verification.

\begin{table}[H]
\centering\small
\setlength{\tabcolsep}{4pt}
\caption{Recovery of two Qwen3.5-4B checkpoints from the same 100 error states in each category.}
\label{tab:feedback-diagnostic}
\label{tab:feedback-recovery-summary}
\begin{tabularx}{\linewidth}{@{}l>{\raggedright\arraybackslash}Xrrr@{}}
\toprule
\textbf{Error type} & \textbf{Training configuration} & \makecell{\textbf{Valid next}\\\textbf{action}} & \makecell{\textbf{Successful}\\\textbf{repair}} & \makecell{\textbf{Final verification}\\\textbf{pass}}\\
\midrule
Field error & Base + CPT1 + SFT & 57\% & 26\% & 20\% \\
 & Base + CPT1 + CPT2 + SFT & 71\% & 41\% & \textbf{33\%} \\
\midrule
Execution failure & Base + CPT1 + SFT & 61\% & 29\% & 23\% \\
 & Base + CPT1 + CPT2 + SFT & 74\% & 45\% & \textbf{36\%} \\
\midrule
Empty result & Base + CPT1 + SFT & 44\% & 17\% & 12\% \\
 & Base + CPT1 + CPT2 + SFT & 58\% & 28\% & \textbf{21\%} \\
\bottomrule
\end{tabularx}
\end{table}

Across all three error types, the checkpoint trained with CPT2 more often takes a valid next action and repairs the error. Its final verification pass rate is also 9--13 percentage points higher. After an empty result, CPT2 raised the share of runs with a valid next action from 44\% to 58\% and the share that reached a verified answer from 12\% to 21\%. It is noted that the gain in final verification is smaller than the gain in valid next actions, since checking a filter can count as a valid next action, while passing final verification also requires the agent to decide whether to change the filter and complete the calculation correctly.

\section{CPT1 and CPT2 Data Examples}
\label{app:cpt-data-examples}
\subsection{CPT1 Capability Cards}
\label{app:cpt1-card-example}
The following examples illustrate four CPT1 capability types in Table~\ref{tab:cpt1-card-types}. Fig.~\ref{fig:cpt1-verification-card} shows the independent check used for the Verification Memory card.

\begin{figure}[H]
\centering
\begin{tcolorbox}[
  enhanced,
  colback=gray!3,
  colframe=blue!45!black,
  colbacktitle=blue!8,
  coltitle=black,
  fonttitle=\bfseries,
  fontupper=\small,
  title={Verification Memory: Pearson correlation},
  boxrule=0.5pt,
  arc=1mm,
  left=3mm,right=3mm,top=2mm,bottom=2mm]
\textbf{Input file:} \texttt{auto-mpg.csv}

\textbf{Question.} Compute Pearson correlation between horsepower and mpg after joint numeric validation. Exclude the nonnumeric missing horsepower tokens without independently shifting rows.

\textbf{Input preview.} Recorded \texttt{(horsepower, mpg)} pairs include \texttt{(130, 18)}, \texttt{(165, 15)}, and \texttt{(150, 18)}.

\textbf{Procedure.} Parse both columns and retain rows where both values are finite numbers. Store each valid pair in SQLite table \texttt{t}, with \texttt{x = horsepower} and \texttt{y = mpg}. Compute the column means and centered cross-products.

\textbf{Reference computation (excerpt).}
\begin{lstlisting}[language=Python,basicstyle=\ttfamily\footnotesize,
  keywordstyle=\color{blue!60!black},showstringspaces=false,
  breaklines=true,columns=fullflexible,keepspaces=true,
  aboveskip=3pt,belowskip=3pt]
mx,my,n = db.execute(
    'select avg(x),avg(y),count(*) from t'
).fetchone()
xy,xx,yy = db.execute(
    'select sum((x-?)*(y-?)),sum((x-?)*(x-?)),'
    'sum((y-?)*(y-?)) from t',
    (mx,my,mx,mx,my,my)
).fetchone()
out = {'paired_rows':n, 'pearson_r':xy/math.sqrt(xx*yy)}
\end{lstlisting}

\textbf{Recorded result.}
\begin{lstlisting}[basicstyle=\ttfamily\footnotesize,
  showstringspaces=false,columns=fullflexible,
  aboveskip=3pt,belowskip=3pt]
paired_rows: 392
excluded_rows: 6
pearson_r: -0.7784267838977761
\end{lstlisting}

\textbf{Numerical check.} The SQLite output matches an independent Python statistical calculation. The paired observations show a negative linear association.
\end{tcolorbox}
\caption{Excerpt of a CPT1 Verification Memory review card. }
\label{fig:cpt1-verification-card}
\end{figure}

The Solver Document on housing values illustrates a complete analysis. It restricts the comparison to groups with at least 30 valid observations and identifies NEAR BAY as having the highest mean block-group median house value. An independent decimal calculation checks each group mean from its sum and count.

The Counterfactual Diagnosis card (Fig.~\ref{fig:cpt1-counterfactual-card}) records independent checks for both the original and the modified rates. Only two events fall under the rate that changes. Together they account for four units, so a 30-cent increase per unit explains the entire 120-cent increase in the total.

\begin{figure}[H]
\centering
\begin{tcolorbox}[
  enhanced,
  colback=gray!3,
  colframe=blue!45!black,
  colbacktitle=blue!8,
  coltitle=black,
  fonttitle=\bfseries,
  fontupper=\small,
  title={Counterfactual Diagnosis: effective-date joins},
  boxrule=0.5pt,
  arc=1mm,
  left=3mm,right=3mm,top=2mm,bottom=2mm]
\textbf{Input:} controlled event and rate tables

\textbf{Question.} Price each event using the account rate valid at its timestamp, requiring exactly one match. Recompute after the later A rate changes from 150 to 180 cents per unit. Rate intervals include the start and exclude the end.

\textbf{Declared inputs.}
\begin{lstlisting}[basicstyle=\ttfamily\footnotesize,showstringspaces=false,
  breaklines=true,columns=fullflexible,keepspaces=true,
  aboveskip=3pt,belowskip=3pt]
events (account, timestamp, quantity):
(A, 1, 2), (A, 5, 3), (A, 9, 1), (B, 5, 4)
rates (account, start, end, cents_per_unit):
(A, 0, 5, 110), (A, 5, 10, 150), (B, 0, 10, 90)
changed rate: (A, 5, 10, 180)
\end{lstlisting}

\textbf{Reference computation (excerpt).}
\begin{lstlisting}[basicstyle=\ttfamily\footnotesize,showstringspaces=false,
  breaklines=true,columns=fullflexible,keepspaces=true,
  aboveskip=3pt,belowskip=3pt]
SELECT e.id, COUNT(r.a), SUM(q*c)
FROM e LEFT JOIN r ON e.a=r.a AND t>=s AND t<z
GROUP BY e.id ORDER BY e.id;
-- Require COUNT(r.a) = 1 for every event before summing.
\end{lstlisting}

\textbf{Recorded results and check.}
\begin{lstlisting}[basicstyle=\ttfamily\footnotesize,showstringspaces=false,
  breaklines=true,columns=fullflexible,keepspaces=true,
  aboveskip=3pt,belowskip=3pt]
base event_cents:     [220, 450, 150, 360]; total: 1180
changed event_cents:  [220, 540, 180, 360]; total: 1300
independent answer comparison: passed for both inputs
\end{lstlisting}

\end{tcolorbox}
\caption{Counterfactual Diagnosis excerpt. Event pricing under a controlled change to an effective-date rate.}
\label{fig:cpt1-counterfactual-card}
\end{figure}

In the Repair Memory card (Fig.~\ref{fig:cpt1-repair-card}), both queries execute successfully, but only SQLite returns \texttt{Math} for the original pattern. Changing \texttt{LIKE} to \texttt{ILIKE} in DuckDB reproduces the SQLite row multiset on the supplied data. That agreement provides the check on the repair.

\begin{figure}[H]
\centering
\begin{tcolorbox}[
  enhanced,
  colback=gray!3,
  colframe=blue!45!black,
  colbacktitle=blue!8,
  coltitle=black,
  fonttitle=\bfseries,
  fontupper=\small,
  title={Repair Memory: SQL dialect adaptation},
  boxrule=0.5pt,
  arc=1mm,
  left=3mm,right=3mm,top=2mm,bottom=2mm]
\textbf{Input:} \texttt{1413.db}, table \texttt{student}

\textbf{Task.} Diagnose and repair the recorded mismatch between SQLite and DuckDB for the following department-name query excerpt.

\textbf{Original query.}
\begin{lstlisting}[basicstyle=\ttfamily\footnotesize,showstringspaces=false,
  breaklines=true,columns=fullflexible,keepspaces=true,
  aboveskip=3pt,belowskip=3pt]
SELECT DISTINCT dept_name FROM student
WHERE dept_name LIKE '%math%';
\end{lstlisting}

\textbf{Observed feedback.}
\begin{lstlisting}[basicstyle=\ttfamily\footnotesize,showstringspaces=false,
  breaklines=true,columns=fullflexible,keepspaces=true,
  aboveskip=3pt,belowskip=3pt]
SQLite rows: [['Math']]
DuckDB rows: []
comparison: row multiset mismatch
\end{lstlisting}

\textbf{Diagnosis and correction.} The source query matches \texttt{Math} in SQLite. Render its pattern comparison as \texttt{ILIKE} in DuckDB to retain that case-insensitive match on the declared input.
\begin{lstlisting}[basicstyle=\ttfamily\footnotesize,showstringspaces=false,
  breaklines=true,columns=fullflexible,keepspaces=true,
  aboveskip=3pt,belowskip=3pt]
-- Rechecked DuckDB query; SQLite retains the original.
SELECT DISTINCT dept_name FROM student
WHERE dept_name ILIKE '%math%';
\end{lstlisting}

\textbf{Recorded recheck.} Both engines returned \texttt{[['Math']]} after the adaptation; their row multisets agreed.
\end{tcolorbox}
\caption{Repair Memory excerpt. A recorded cross-engine mismatch and rechecked adaptation of a SQL query fragment.}
\label{fig:cpt1-repair-card}
\end{figure}

\subsection{A CPT2 Tool-Interaction Trajectory}
\label{app:cpt2-trajectory-example}

Fig.~\ref{fig:openhands-merchant-fraud-repair} shows how the agent used the column names printed by the failed call to select the two temperature columns in the run described in Section~2.2.2.

\begin{figure}[H]
\centering
\begin{tcolorbox}[
  enhanced, colback=gray!3, colframe=blue!45!black,
  colbacktitle=blue!8, coltitle=black,
  fonttitle=\bfseries, fontupper=\small,
  title={OpenHands trajectory for the El Ni\~no temperature comparison},
  boxrule=0.5pt, arc=1mm, left=3mm, right=3mm, top=2mm, bottom=2mm]
\textbf{Task.} In \texttt{elnino.csv}, which has the larger standard deviation, air temperature or sea surface temperature?

\textbf{Agent --- cell 2.} The agent printed the headers and looked for \texttt{Air Temp} and \texttt{Sea Surface Temp}. When neither name matched, it searched for lowercase \texttt{temp}.

\textbf{Jupyter output (excerpt).}
\begin{lstlisting}[basicstyle=\ttfamily\footnotesize,showstringspaces=false,columns=fullflexible,keepspaces=true,aboveskip=2pt,belowskip=2pt]
[..., ' Air Temp', ' Sea Surface Temp']
ValueError: No objects to concatenate
\end{lstlisting}

\textbf{Agent --- cell 3.} Both headers began with a space and used a capital T in \texttt{Temp}. The agent stripped the column names, converted the two fields to numeric values, and calculated their sample standard deviations.

\textbf{Jupyter output (excerpt).}
\begin{lstlisting}[basicstyle=\ttfamily\footnotesize,showstringspaces=false,columns=fullflexible,keepspaces=true,aboveskip=2pt,belowskip=2pt]
       Air Temp  Sea Surface Temp
std    1.816429          2.057428
\end{lstlisting}

\textbf{Post-run answer check.} The submitted answer, sea surface temperature, matched the reference. An independent calculation from the CSV reproduced both standard deviations to six decimal places.
\end{tcolorbox}
\caption{OpenHands excerpted regression run. Tool calls are summarized, and terminal outputs are shortened. The answer check comes from a separate post-run verification record.}
\label{fig:openhands-merchant-fraud-repair}
\end{figure}

\section{Discussion and Limitations}

The ablation results in Table~\ref{tab:cpt-stage-ablation} evaluate capability cards and tool-interaction trajectories in separate CPT runs. An open question is how to divide a fixed CPT token budget between the two when training them in sequence. Varying the share of tokens assigned to each stage while keeping replay and subsequent SFT and RL fixed would show how that allocation affects the final agent.

On the same replay queries, on-policy distillation outperformed SFT replay on DABStep and kept 4B scores closer to the base model on general-capability evaluations (Tables~\ref{tab:cpt-stage-ablation} and~\ref{tab:pilot-general-80}). A separate question is how much the CPT1 data mixture contributes to retention. 

DABStep and CoDA-Bench evaluate tasks with reference answers. Whether Agentic CPT also helps agents choose an appropriate method for an open-ended analysis remains our future work.

\end{document}